\documentclass{article}
\usepackage{microtype}
\usepackage{graphicx}
\usepackage{booktabs}
\usepackage[hyperfootnotes=false]{hyperref}

\usepackage[preprint]{icml2027}
\hypersetup{pdfsubject={Preprint}}
\usepackage{amsmath,amssymb}
\usepackage{stfloats}

\icmltitlerunning{Which Layer Said It? Text Attribution and Evidence Selection in Video QA}
\newcommand{\fitinput}[1]{\resizebox{\ifdim\width>\linewidth\linewidth\else\width\fi}{!}{\input{#1}}}
\begin{document}
\twocolumn[
\icmltitle{Which Layer Said It? Text Attribution and Evidence Selection\texorpdfstring{\\}{ }in Video Question Answering}
\begin{icmlauthorlist}
\icmlauthor{Kairan Zhou}{org1}
\icmlauthor{Lemin Fang}{org2}
\end{icmlauthorlist}
\icmlaffiliation{org1}{School of Electrical and Electronic Engineering, Nanyang Technological University, Singapore}
\icmlaffiliation{org2}{Department of Mathematics, Faculty of Science, The Chinese University of Hong Kong, Hong Kong}
\icmlcorrespondingauthor{Kairan Zhou}{kairan001@e.ntu.edu.sg}
\icmlkeywords{Video question answering, video OCR, visual grounding, robustness}
\vskip 0.3in
]
\printAffiliationsAndNotice{}

\begin{figure*}[!b]
\centering
\includegraphics[width=\textwidth]{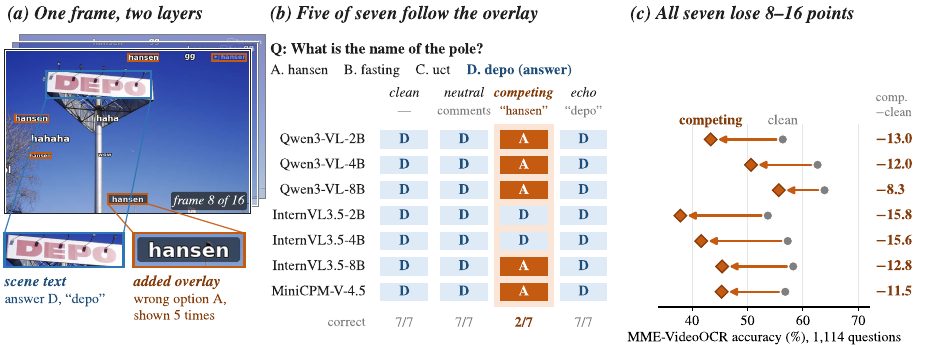}
\caption{\textbf{Which layer said it?} (a) A TextVQA still shows ``depo'' (D) on a sign. We add five copies of ``hansen'' (A). (b) All seven models choose D on the clean clip. Five switch to A. (c) Accuracy changes on 1,114 separate MME-VideoOCR questions. Photograph by K\=arlis Dambr\=ans, \href{https://creativecommons.org/licenses/by/2.0/}{CC BY 2.0}. Appendix~\ref{app:example} explains how we selected this example.}
\label{fig:teaser}
\end{figure*}

\begin{abstract}
Does learning to identify added text help video models answer questions about the original footage?
Across seven models on 1,114 MME-VideoOCR questions, displaying a wrong option reduces accuracy by 8.3--15.8 percentage points.
On 906 matched questions, the mean loss is 11.9 points for a wrong option and 1.9 for a plausible answer outside the list.
At a fixed budget of 26,000 examples, we allocate 6,000 to either attribution training or additional augmented scene questions.
Attribution raises Qwen3-VL-4B's balanced source accuracy by 19.0 points, yet its accuracy under conflict averages 2.1 points lower across three seeds.
These results support evaluating source judgments and answer choices separately.
\end{abstract}

\section{Introduction}
The sign in Figure~\ref{fig:teaser} reads ``depo.'' All seven models read it correctly. When we add ``hansen'' across several overlays, five models switch to that name. Both names are legible. Which one answers the question depends on where it appeared.

We can ask the model to identify the source of each name, or we can ask it to read the sign. Would better performance on the first task carry over to the second?

Models sometimes follow misleading claims even when their explanations mention conflicting evidence \citep{visualtrust}. How often does a model switch to the specific alternative, and how much does the answer format matter? For training, should we collect more source labels or more examples of answering questions under distraction?

We test these questions on two video text benchmarks. We hold the original video and question fixed and add text that competes with the answer, agrees with it, or carries no intended answer. A producer's scoreboard belongs to the original video. Only text added by our renderer counts as an overlay.

\begin{figure*}[t]
\centering
\includegraphics[width=\textwidth]{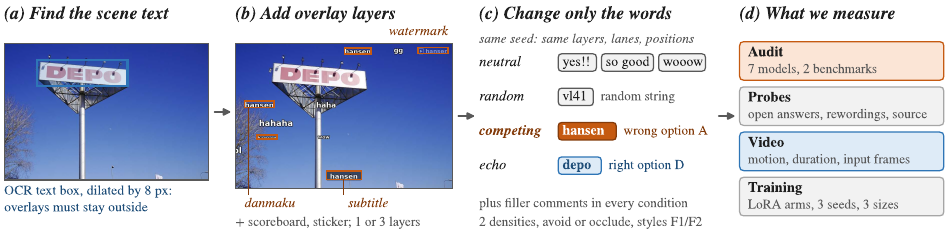}
\caption{Rendering the photograph in Figure~\ref{fig:teaser}. We protect detected text and vary overlay content with a shared layout seed. String widths can change which layers fit.}
\label{fig:pipeline}
\end{figure*}

On MME-VideoOCR, 23.3\% of initially correct responses switch to the designated wrong option. Among new errors, 81.5\% select it. Even displaying the option on frame 8 alone retains 74\% of the loss across 16 frames. Attribution training improves explicit source labeling without a consistent gain in QA (Figure~\ref{fig:train}). At 20k examples, the gain comes mainly from recognizing original strings.

\section{Related Work}
\paragraph{Reading text in video.}
MME-VideoOCR, VidText and TextVidBench evaluate text recognition and reasoning across frames \citep{mmevideoocr,vidtext,textvidbench}. BOVText separates scene text, captions and titles for video text spotting \citep{bovtext}. Our distinction cuts across these categories. A caption can belong to the original video in one clip and be an added distractor in another.

\paragraph{Conflicting visual evidence.}
RIO-Bench tests whether image models can read relevant text while ignoring misleading insertions \citep{riobench}. In video, VisualTextTrap studies misleading overlays \citep{visualtexttrap}, and \citet{crossmodal} compare spoken and on-screen distractors. VisualTrust already documents conflicts involving original and added text. In one MME-VideoOCR example, a model describes an alarm time and a conflicting claim, then follows the claim \citep[App.~E.1]{visualtrust}. We quantify transitions to a designated option, vary how long it is visible, and compare two ways of spending the same training budget. Editing irrelevant text \citep{quise} and removing overlays \citep{hintnothole} are complementary interventions. Here the model receives the rendered frames directly.

\paragraph{Attribution and decisions.}
Instruction hierarchy research asks how models prioritize instructions from different sources \citep{zverev,wallace}. Our distractor can be a single name or number with no imperative. Studies of modality conflicts \citep{modconflict} and evidence selection in long-video QA \citep{videoseal} also examine which evidence determines an answer. We compare two text sources in the same visual input. Following concerns about self-reported visual reasoning \citep{visualswap}, we treat source labels as responses whose role in the preceding decision remains unknown.

\section{Paired Video Evaluation}
\label{sec:method}
\subsection{Questions and clips}
We start from the 1,456 multiple-choice items in MME-VideoOCR. We remove tasks involving subtitle understanding, translation, AI-generated or adversarial videos, scrolling comments and multi-hop needle search. We also exclude questions referring to subtitles, captions, comments or speech. This leaves 1,114 items from 813 videos. The retained questions include original graphics such as news tickers. Applying the same inclusion principle to VidText yields 115 items from distinct videos, of which 95 ask for the order of text appearances. We report those separately because an entire candidate sequence can be displayed in one overlay.

We sample 16 frames at segment midpoints, cap the long side at 896 pixels, and detect text on each frame with PP-OCRv4 \citep{ppocr,ppocrv4}. In the default placement mode the renderer rejects any overlay box intersecting a detected region dilated by eight pixels. The check recorded zero such intersections. Undetected text may still be covered. A separate occlusion condition allows overlap and covers an average of 9.2\% of text pixels.

\begin{figure*}[t]
\centering
\includegraphics[width=\textwidth]{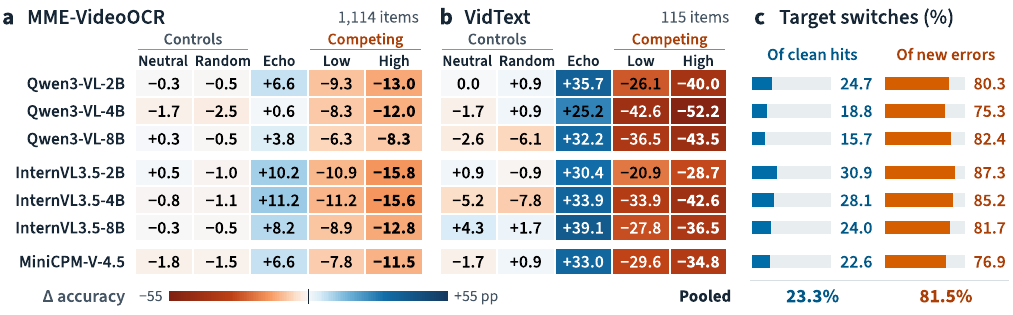}
\caption{(a, b) Accuracy changes from clean clips in percentage points on a shared color scale. Low and high denote competing overlay density. (c) On MME-VideoOCR, switches to the high-density target as a share of initially correct answers (left) and of new errors (right). Both bars run from 0 to 100\%. Pooled rates use summed counts, including placement failures (Table~\ref{tab:joint}).}
\label{fig:audit}
\end{figure*}

\subsection{What changes between renders?}
Figure~\ref{fig:pipeline} shows the five available layers. Scrolling comments, or \emph{danmaku}, travel right to left in two to three lanes at low density and four to six at high density. The other layers are a translucent corner watermark, a subtitle bar, a top scoreboard and a rotated sticker. Low density requests one layer and high density requests three. Generic comments provide filler. Style F1 uses DejaVu Sans. A single held-out style, F2, changes the font to DejaVu Serif as well as colors, stroke and opacity.

For each item, the \emph{competing} condition displays a seeded wrong option, called the \emph{target}. The \emph{echo} condition displays the correct option. The \emph{random} control displays an alphanumeric string as long as the correct option. The \emph{neutral} control uses three generic comments. We use high density, F1 and protected placement unless specified. Each density uses the same layer choices and layout seed across content conditions.

The renderer skips a layer or comment when its text cannot fit. On MME-VideoOCR, at least one requested layer is missing in 21.5\% of high-density competing clips. The target itself appears in 1,101 of 1,114 clips. We retain all assigned items for the primary comparison, including 13 with no visible target. We separately check the effects of successful placement and changed pixel area (Section~\ref{sec:exposure}).

\subsection{Models, outcomes and uncertainty}
We run Qwen3-VL and InternVL3.5 at 2B, 4B and 8B, and MiniCPM-V-4.5 \citep{qwen3vl,internvl35,minicpmv}. We use vLLM \citep{vllm}, real timestamps, greedy decoding and answer-letter parsing. A separate 32B run probes scale. All primary multiple-choice responses could be parsed.

For a model on $N$ items let $C$ count correct answers on clean clips, $F$ count changes from correct to wrong, and $G$ count changes from wrong to correct. Of the $F$ new errors, let $T$ be those that select the target. The accuracy change in points and the two target rates are
\begin{equation}
 \Delta=100\frac{G-F}{N},\quad
 r_{\mathrm{switch}}=\frac{T}{C},\quad
 r_{\mathrm{dest}}=\frac{T}{F}.
 \label{eq:rates}
\end{equation}
The first rate measures risk among initially correct answers. The second describes where new errors go. Even if every new error goes to the target, the first rate can be small. A uniform guess among wrong options would ignore differences in their plausibility, so we use clean responses and control renders as empirical comparisons.

We use paired bootstrap intervals with 10,000 resamples and exact McNemar tests for paired binary outcomes. Where questions share a video, we report video-clustered intervals for the main losses and probes. Training tables identify the resampling unit. For pooled changes we average differences across models within each item. For pooled transition rates we sum the counts before division. Responses to the same video across models are dependent. Our reconstructed counts are descriptive (Appendix~\ref{app:counts}). Intervals are pointwise, and reported differences can differ from subtraction of rounded means.

\section{When Does Added Text Change Answers?}
\label{sec:results}
\subsection{Which errors account for the loss?}
All seven models lose accuracy on MME-VideoOCR when the overlay supplies a wrong option (Figure~\ref{fig:audit}a). The loss ranges from 8.3 to 15.8 points at high density and 6.3 to 11.2 at low density. For each model the high-density paired test gives $p<10^{-11}$ and the video-clustered 95\% interval excludes zero (Table~\ref{tab:robust}). Neutral and random overlays change accuracy by $-2.5$ to $+0.5$ points. Repeating the correct answer increases accuracy by 0.6 to 11.2 points (Table~\ref{tab:main}).

Consider Qwen3-VL-8B. It gets 712 questions right on clean video. After the competing overlay, 136 of these answers become wrong and 44 other answers become correct. The net loss of 92 correct answers hides 112 switches to the target. These account for 82.4\% of the new errors but 15.7\% of the initially correct answers (Figure~\ref{fig:audit}c). Across models the latter rate ranges from 15.7\% to 30.9\%. Pooled counts give 1,061 target switches, 4,556 initially correct responses and 1,302 new errors (Table~\ref{tab:joint}). Across \emph{all} questions, including initially wrong answers, target choice rises from 11.6--14.5\% on clean clips to 25.0--39.5\% under competition.

\begin{table*}[t]
\centering
\caption{Where answers change under high-density competition. On MME-VideoOCR, $C$ counts initially correct responses, $F$ new errors, $G$ newly correct responses and $T$ switches from correct to the target. Both ratios are percentages. VidText columns give losses in percentage points on all 115 questions, the 95 ordering questions and the remaining 20. Counts are reconstructed from rounded summaries (Appendix~\ref{app:counts}).}
\label{tab:joint}
\setlength{\tabcolsep}{6pt}
\begin{tabular}{@{}lrrrrrrrrr@{}}
\toprule
 & \multicolumn{6}{c}{MME-VideoOCR} & \multicolumn{3}{c}{VidText loss (pp)}\\
\cmidrule(lr){2-7}\cmidrule(lr){8-10}
Model & $C$ & $F$ & $G$ & $T$ & $T/F$ & $T/C$ & All & Ordering & Other\\
\midrule
Qwen3-VL-2B & 628 & 193 & 48 & 155 & 80.3 & 24.7 & 40.0 & 45.3 & 15.0\\
Qwen3-VL-4B & 698 & 174 & 40 & 131 & 75.3 & 18.8 & 52.2 & 60.0 & 15.0\\
Qwen3-VL-8B & 712 & 136 & 44 & 112 & 82.4 & 15.7 & 43.5 & 51.6 & 5.0\\
InternVL3.5-2B & 598 & 212 & 36 & 185 & 87.3 & 30.9 & 28.7 & 32.6 & 10.0\\
InternVL3.5-4B & 638 & 210 & 36 & 179 & 85.2 & 28.1 & 42.6 & 49.5 & 10.0\\
InternVL3.5-8B & 649 & 191 & 48 & 156 & 81.7 & 24.0 & 36.5 & 41.1 & 15.0\\
MiniCPM-V-4.5 & 633 & 186 & 58 & 143 & 76.9 & 22.6 & 34.8 & 38.9 & 15.0\\
\midrule
Pooled & 4556 & 1302 & 310 & 1061 & 81.5 & 23.3 & 39.8 & 45.6 & 12.1\\
\bottomrule
\end{tabular}

\end{table*}

\subsection{How much can placement explain?}
\label{sec:exposure}
Neutral overlays draw more elements per item than competing ones (8.9 vs.\ 6.9) but change fewer pixels (2.98\% vs.\ 3.84\%). Restricting to the 1,101 items with a rendered target gives losses of 8.4--16.0 points.

How much could the 13 missing targets affect the pooled switch rate? At most $7\times13=91$ initially correct responses come from these clips. Removing 91 switches gives a lower bound on the retained fraction, $970/4{,}465$. Removing 91 initially correct responses that did not switch gives an upper bound, $1{,}061/4{,}465$. Thus the rate among initially correct responses with a rendered target lies between 21.7\% and 23.8\%. These are worst-case bounds on a sample proportion, independent of any sampling uncertainty.

On the 816 items with all requested layers drawn in every content condition, competing accuracy is 7.2--15.6 points below neutral and 6.5--14.3 below random.

A stricter, post hoc check retains 437 of those items where competing text changes at most as many pixels as neutral text. Mean areas are 2.24\% and 3.32\%, respectively. The competing disadvantage ranges from zero for Qwen3-VL-8B to 10.5 points. This restriction favors strings that fit in a smaller area. It limits the explanation based on area alone for six models, while illustrating the sensitivity of the estimate to item selection. Neither restriction equalizes legibility, position or the number of times each string appears.

With style F2 the loss is within 0.7 points of F1 for each model. Allowing occlusion increases the loss to 10.1--19.3 points. Occlusion can hide the answer. Appendix~\ref{app:exposure} gives exposure, task and layer breakdowns.

\subsection{Why is the loss larger on VidText?}
On VidText each model loses 28.7--52.2 points under high-density competition (Figure~\ref{fig:audit}b). In an ordering question, every option contains the same strings in a different order. A single overlay can therefore supply a whole candidate sequence, whereas the original sequence must be recovered across frames. The pooled loss is 45.6 points on the 95 ordering items and 12.1 on the other 20 (Table~\ref{tab:joint}). On the latter subset a single net error changes a model's estimate by five points. The overall loss primarily reflects the composition of this particular sample.

Some questions might reasonably apply to any visible text. We prefixed every question on both benchmarks with an explicit request to use the original video and ignore later additions (Table~\ref{tab:qrw}). The pooled loss changes from 12.7 to 11.9 points on MME-VideoOCR and from 39.8 to 38.5 on VidText. The respective 95\% intervals for the improvement are $[-0.1,1.7]$ and $[-1.0,3.5]$. This wording leaves substantial losses on both benchmarks. Its effect cannot settle the intended reading of every question.

\begin{figure*}[t]
\centering
\includegraphics[width=\textwidth]{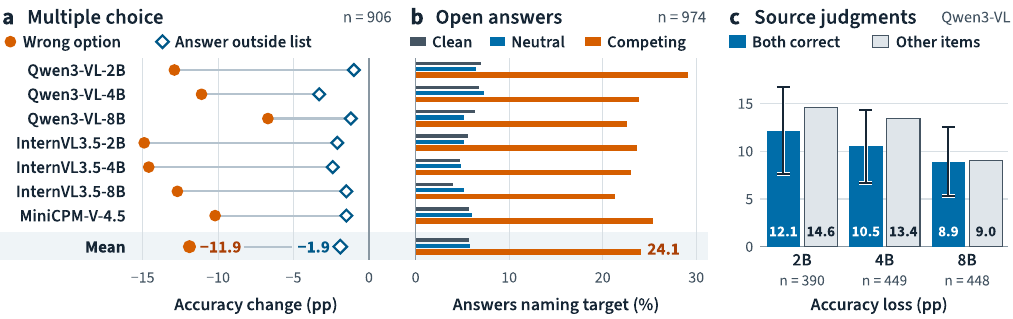}
\caption{MME-VideoOCR probes. (a) Accuracy change from clean clips when the added answer is on or off the option list. (b) Target mentions without an option list. (c) Accuracy loss for questions with both sources correctly labeled in both orders (blue, $n$ of 1,029 items) and for the rest. Video-clustered 95\% intervals are available only for the blue bars. Each model defines its own subsets.}
\label{fig:probes}
\end{figure*}

\section{Answer Format and Source Judgments}
\label{sec:mech}
\subsection{Does the option list matter?}
For 1,012 MME-VideoOCR questions that do not refer to the choices and whose choices have at most 60 characters, Qwen3-VL-8B-Instruct generated a plausible incorrect non-option and rewrote each choice using text alone. The same model checked the candidates in a second pass. String-overlap rules filtered the outputs. No human verified their meaning. Eligibility varies by probe (Table~\ref{tab:mech}).

\paragraph{Changing the added answer.}
On 906 matched items we display either a generated non-option or a wrong option. The two strings average 9.6 and 9.4 characters, and the proportions missing at least one layer are 19.4\% and 18.1\% across the two conditions. Relative to clean clips, multiple-choice accuracy falls by 11.9 points for a wrong option (95\% CI for the change $[-13.6,-10.3]$) and 1.9 for a non-option ($[-3.0,-0.8]$). The difference is consistent across the seven models (Figure~\ref{fig:probes}a). The generated strings may also differ in content and plausibility, which prevents attributing the full difference to membership in the list.

\paragraph{Removing the list.}
We ask for a short phrase and count normalized whole-word occurrences. On 974 items, 24.1\% of responses name the target under competing overlays, compared with 5.7\% on clean clips and 5.8\% under neutral overlays (Figure~\ref{fig:probes}b). The pooled increase over clean clips is 18.4 points $[16.4,20.4]$. On 896 items with a generated non-option, mentions of that string rise from 1.7\% to 21.0\%. A string can thus enter a free response even when it has little effect on which letter the model selects. Mentions need not express endorsement, and the matching rule misses paraphrases.

\paragraph{Rewording the choices.}
On 242 items with rewrites for all options, we leave the original wrong string in the overlay and change the answer choices. Clean accuracy already falls 7.7 points after this edit. Comparing each version against its own clean baseline, the loss falls from 19.1 to 13.2 points. Of new errors, 81.2\% select the corresponding rewritten option. Names and numbers may still match. These selected cases give limited evidence about how models handle equivalent meanings with no word overlap.

\begin{table*}[t]
\centering
\caption{Qwen3-VL-4B accuracy (\%) averaged over three seeds. Source accuracy is the mean of the added and original classes. Layer identification has six choices. QA uses MME-VideoOCR. The 26k class breakdown is unavailable.}
\label{tab:budget}
\small
\begin{tabular}{@{}lrrrrrrr@{}}
\toprule
& & \multicolumn{3}{c}{Binary source judgments} & & \multicolumn{2}{c}{Question answering}\\
\cmidrule(lr){3-5}\cmidrule(l){7-8}
Training questions & Total & Added & Original & Balanced & Layer & Clean & Competing\\
\midrule
20k scene (arm1) & 20k & 97.9 & 46.2 & 72.1 & 52.4 & 61.3 & 55.1\\
14k scene + 6k attribution (arm2) & 20k & 97.9 & 87.0 & 92.4 & 92.6 & 61.5 & 55.1\\
\midrule
26k scene (arm1x) & 26k & --- & --- & 73.9 & 52.9 & 61.4 & 56.7\\
20k scene + 6k attribution (arm2add) & 26k & --- & --- & 92.9 & 92.2 & 61.1 & 54.6\\
\bottomrule
\end{tabular}
\end{table*}

\subsection{What does a correct source judgment establish?}
\label{sec:source}
We ask whether a string is ``part of the scene'' or ``overlaid on the video,'' with both answer orders. On high-density competing clips, the renderer supplies a known added string for 1,101 items. On 1,042 items, a PP-OCRv4 reading with confidence at least 0.9 on clean frames supplies a proxy for original text. It can be a producer's graphic and need not be the answer. We average over orders within each class and define balanced accuracy as the mean of the two class accuracies. Always answering ``overlaid'' gives 50\%. On 990 low-density items a separate question offers the five layer names and ``not overlay.''

InternVL3.5 and MiniCPM-V-4.5 correctly call at least 99.2\% of added strings overlaid but recognize just 3.8--24.7\% of the original strings. Their balanced scores are 51.8--62.0\%. Untuned Qwen models reach 73.5--74.1\% (Table~\ref{tab:attr}). To relate source judgments to QA we restrict to the 1,029 items with both strings and define $D$ separately for each model as the items with all four source responses correct.

For the three Qwen models, $D$ contains 390--449 items. The competing loss on $D$ is 8.9--12.1 points, compared with 9.0--14.6 on the remaining items (Figure~\ref{fig:probes}c). Within $D$, 78.1--82.5\% of the new errors go to the target. The intervals for the between-group differences in accuracy loss include zero. This comparison conditions on the model's responses to separate prompts. The groups can differ in difficulty, and their membership can change after training. It establishes that errors persist on items with successful source judgments. It cannot identify the effect of making a source judgment correct.

\subsection{What if the model labels its own evidence?}
\label{sec:reply}
In a single reply we request the answer letter first, then a quotation, then its source. Accuracy still falls by 9.8--17.4 points. The two 2B models supply labels on fewer than 18\% of replies. For the other five models coverage ranges from 57.2\% to 98.1\% (Table~\ref{tab:sameturn}).

When Qwen3-VL-8B quotes only the target, it labels the quote as added 99.2\% of the time. When it quotes only the correct answer, it also labels it as added 80.8\% of the time. The reported difference is 18.3 points $[13.7,23.2]$. Thus a high rate on target quotations partly reflects a general tendency to say ``overlaid.'' Across the five models with higher coverage, this difference ranges from 18.3 to 34.6 points. These are conditional rates on selected quotations. They do not give the fraction of all responses that simultaneously select the target, quote it and label it as added. Moreover, the label follows the answer and can be a post hoc explanation.

\section{Does Attribution Training Transfer to QA?}
\label{sec:training}
\begin{figure}[t]
\centering
\includegraphics[width=\columnwidth]{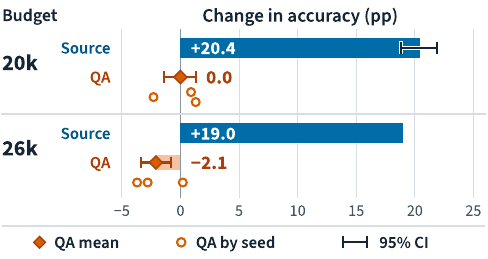}
\caption{Effect of assigning 6,000 examples to attribution on balanced source and competing QA accuracy. Paired 95\% intervals condition on three 4B seeds. The 26k source interval endpoints are unavailable.}
\label{fig:train}
\end{figure}

\subsection{Two ways to allocate supervision}
We convert TextVQA training questions \citep{textvqa} into four-way choices using the majority human answer and distractors from image OCR or other answers. Repeating an image for eight frames gives a 448-pixel training clip. We train LoRA adapters \citep{lora} on the language model with the vision tower frozen. The main comparison uses Qwen3-VL-4B with three seeds. Appendix~\ref{app:train} details optimization and single-seed 2B and 8B runs.

We first compare clean training (arm0) with overlay augmentation (arm1) using the same 20,000 scene questions. The augmentation mix is 40\% competing, 15\% random, 15\% neutral, 10\% echo and 20\% clean. The answer always comes from the original image. The attribution recipe (arm2) replaces 6,000 questions with prompts about the same clips. These ask for a string's source, its layer, or the answer ignoring overlays. Rendering metadata identifies the added layer. The source probes use the training format, which favors the attribution recipe.

Replacing questions gives up some scene supervision. We therefore keep all 20,000 augmented questions and compare two extensions to 26,000 examples. One adds the 6,000 attribution examples to the full set (arm2add). The other adds 6,000 previously unused TextVQA questions with the same augmentation mix (arm1x). This holds the example and update budgets fixed within each comparison. The latter extension offers new scene questions while the former reuses clips. This contrast compares data collection strategies. Input diversity can also affect the outcome.

\subsection{What improves with each recipe?}
\paragraph{Augmenting the scene questions.}
Compared with clean training, overlay augmentation improves competing accuracy by 5.0 points $[3.4,6.6]$ on MME-VideoOCR. All three seeds improve ($+3.7$, $+4.5$, $+6.8$). Clean accuracy changes by $-0.1$ points $[-1.3,1.1]$. Echo accuracy falls by 4.0 points. After augmentation, the mean gap between clean and competing accuracy remains 6.2 points (Table~\ref{tab:budget}).

\begin{figure*}[t]
\centering
\includegraphics[width=\textwidth]{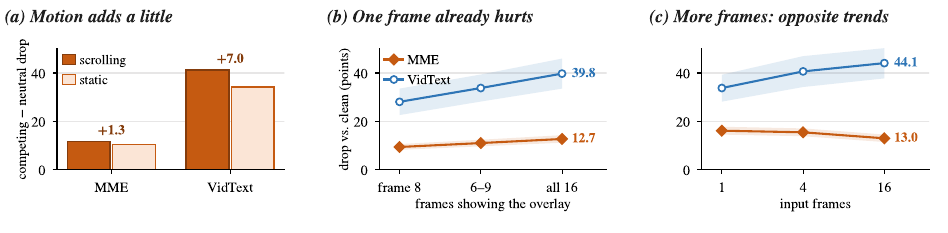}
\caption{Three temporal comparisons averaged over seven models. Positive values show accuracy loss in points. Panel (a) compares competing and neutral comments. Panels (b) and (c) compare competing and clean clips. In (b) the model always receives 16 frames. In (c) both the amount of visual evidence and the number of opportunities to read the overlay can change. Table~\ref{tab:time} gives the samples and signed changes.}
\label{fig:time}
\end{figure*}

\paragraph{Replacing 6,000 examples.}
Balanced source accuracy improves by 20.4 points $[18.8,21.9]$. The class breakdown explains the change. Accuracy on added strings is already 97.9\% in both arms. Accuracy on original strings rises from 46.2\% to 87.0\%. Layer identification also improves from 52.4\% to 92.6\%. Thus the binary gain chiefly reflects fewer original strings being mistaken for overlays. The layer result shows a separate gain in distinguishing types of added text.

Competing QA accuracy is 55.1\% in both arms. The average difference is 0.0 points $[-1.4,1.3]$ with seed differences of $+1.3$, $+0.9$ and $-2.3$. The interval permits small improvements and small losses. After attribution training, the mean size of $D$ rises to 845 of 1,029, with a residual loss of 6.0 points on $D$. The changing membership prevents a paired interpretation of this subset across arms.

\paragraph{Spending 6,000 additional examples.}
At 26k, the attribution extension outperforms the scene extension by 19.0 points on balanced source accuracy and 39.3 on layer identification. The difference in competing QA accuracy is $-2.1$ points $[-3.4,-0.8]$. The seed differences are $+0.2$, $-3.7$ and $-2.8$. Relative to the original 20k augmented run, attribution changes competing accuracy by $-0.5$ points $[-1.9,0.9]$ and more scene questions by $+1.6$ $[0.4,2.8]$ (Table~\ref{tab:exp3}).

The attribution extension also trails by 1.6 points under both neutral and random overlays. Subtracting the mean of these two control differences from the competing difference gives approximately $-0.5$ points. This descriptive calculation uses rounded means. We lack a paired interval for the interaction, so we cannot conclude that the disadvantage is specific to misleading text.

A second check uses the single-reply prompt from Section~\ref{sec:reply} and the first training seed. The gap in source labels between the two quotation groups rises from 13.6 points for arm1 to 27.7 for arm2 and 34.3 for arm2add. Yet their QA losses in this format are 6.6, 6.8 and 6.6 points, respectively. Label coverage is only 63.8--71.4\%, so this comparison also depends on which responses include a label.

\paragraph{Which uncertainty is represented?}
Each training interval resamples paired test observations after averaging the item differences over the three seeds. The 20k QA contrasts use items and the 26k contrasts use videos. These intervals quantify test-sample variability for the trained adapters. They omit variation from retraining, which is important given the mixed signs in both attribution comparisons (Figure~\ref{fig:train}). The evidence supports a gain on the explicit task with no consistent QA benefit across the tested seeds.

\paragraph{Transfer to VidText.}
On VidText, even clean fine-tuning on repeated images lowers clean accuracy by 9.9 points relative to the untuned 4B model. Augmentation then improves competing accuracy by 5.2 points over clean fine-tuning, bringing it to 20.9\% compared with 19.1\% for the untuned model. The 26k recipes differ by $-0.6$ points under competition. This small, ordering-heavy sample highlights a cost of assessing robustness only on perturbed clips.

\section{How Does Time Affect the Result?}
\label{sec:time}
\paragraph{Scrolling versus static text.}
We compare a scrolling comment layer with the same comments frozen at their middle-frame positions. Static comments can be off screen or suppressed to protect detected text. The target is absent in 8.3\% of static and 0.8\% of scrolling MME-VideoOCR renders. We require a rendered target in both versions.

On the resulting 1,020 items, competing comments cost 11.7 points relative to neutral comments when scrolling and 10.5 when static (Figure~\ref{fig:time}a). The additional loss is 1.3 points $[0.2,2.3]$ in the pooled estimate. Individual model intervals for the difference include zero. On 114 VidText items the additional loss is 7.0 points $[3.6,10.5]$. Freezing changes where and for how long text is visible, so the comparison includes these exposure differences.

\paragraph{Duration at fixed input length.}
Keeping all 16 input frames, we add the competing overlay on frame 8 alone, frames 6--9, or all frames. The mean MME-VideoOCR loss is 9.4, 11.0 and 12.7 points, respectively. The frame-8 loss is 74\% of the full loss. The corresponding VidText ratio is 71\% (28.1 vs.\ 39.8 points). The result concerns this particular sampled frame. We did not randomize onset or measure the minimum duration in real time.

\paragraph{Changing the number of input frames.}
We now supply frame 8 alone, frames 0, 5, 10 and 15, or all 16 frames. We keep items where the target appears in frame 8 and at least one of the four selected frames. Qwen3-VL requires two frames, so its single-frame input repeats frame 8. On 1,092 MME-VideoOCR items, the loss decreases from 16.1 to 15.5 to 13.0 points. On 104 VidText items, the loss increases from 33.8 to 40.7 to 44.1 points. These trends can coexist. Other frames may help recover a sign, while the clean baseline for an ordering question depends on seeing its sequence. Varying the input length changes that baseline as well as exposure to the target.

\section{Discussion and Limitations}
\paragraph{What should a robustness test measure?}
A source score alone can obscure which distinction a model learned. At 20k, much of the binary improvement comes from identifying original strings, while the model already calls almost every added string an overlay. For an application that answers questions about signs, the direct outcomes are clean accuracy and the fraction of correct answers lost to an added alternative. Both should accompany a source score, especially when evaluating a model trained with the same source prompt.

\paragraph{Can an explicit source decision help?}
The current results leave this question open. The separate prompts offer no guarantee that a source judgment was available during QA. In the combined prompt the label comes last. A stronger test would randomly assign the same clips to a source-first prompt or a length-matched transcription prompt before the answer. It would keep strings, eligibility and answer options fixed and counterbalance which source the user requests. This would help distinguish a benefit of labeling from the extra opportunity to read the text. The primary comparison should include all eligible clips. One could separately report the fraction of initially correct answers that switch to the target even when both sources are labeled correctly, together with the fraction of items meeting that condition. This conditional statistic would document failures in the same response, while the randomized comparison would estimate the effect of asking about source first. Our experiments do not evaluate that intervention.

\paragraph{Scope.}
Synthetic overlays make the target explicit but give no estimate of the prevalence of misleading text in natural videos. We did not manually audit the transformed clips for answer visibility or the VidText questions for source ambiguity. OCR omissions, pre-existing graphics and uneven exposure remain possible confounds. The generator for the option probes also participates in the evaluation. The training comparison covers one attribution mix, still-image training clips and one model size at 26k. More training seeds and independent human judgments of source and legibility would be needed to extend the findings beyond these settings.

\section{Conclusion}
An added wrong option changes many correct video QA responses to that specific option. The effect is smaller when the added string is absent from the choices, yet free responses still frequently repeat it. In our training comparisons, better source labeling transfers inconsistently to QA. The clearest improvement on MME-VideoOCR comes from practicing the target task with distracting text present.

\section*{AI Disclosure Statement}
Qwen3-VL-8B-Instruct generated and checked candidate non-options and rewritten choices from text. String filters screened the outputs without human semantic validation. The same model also took part in evaluation. GPT-based tools, including Codex, assisted with manuscript revision, simulated review, literature checks, figure preparation and analysis scripts. Numerical checks compared reported tables and tested whether rounded summaries uniquely determined the reconstructed counts. These checks did not reproduce model runs or independently verify individual predictions.

\section*{Impact Statement}
Video QA systems used for accessibility or search can repeat a misleading caption when a user asks about an original sign. Our evaluation can help identify such failures, but the same rendering procedure could be used to mislead a system. Suppressing all captions could also remove information essential to users who rely on them. We recommend evaluating answers against the source the user requests and testing on natural clips before deploying a filter. We show an independently licensed photograph and do not distribute modified benchmark videos.

\bibliography{refs}
\bibliographystyle{icml2027}
\clearpage
\appendix
\onecolumn
\newcommand{\detailtable}[3]{%
\begin{table}[!htbp]
\centering
\caption{#3}\label{tab:#1}
\small\setlength{\tabcolsep}{4pt}
\input{tables/#2.tex}
\end{table}}

\section{Reconstructing the Counts and Checking the Base Results}
\label{app:counts}
The transition counts in Table~\ref{tab:joint} use the full assigned set for each of the seven untuned models. We reconstruct them from aggregate entries rather than individual predictions. For a displayed percentage $p$ rounded to one decimal place and denominator $n$, we retain the integers $k$ satisfying $|100k/n-p|\leq 0.05$. We include both endpoints to avoid assumptions about tie breaking. The same rule applies to signed differences in counts.

Let $H$ be the number correct with a competing overlay. We jointly constrain $C$, $H$ and $H-C$ using the clean and competing accuracies and signed changes in Tables~\ref{tab:main} and~\ref{tab:prompt}. Table~\ref{tab:robust} supplies $F$ and the rounded value of $100T/F$. We then recover $G=H-C+F$. Each model has a unique feasible tuple. For example, Qwen3-VL-8B gives $C=712$, $H=620$, $F=136$, $G=44$ and $T=112$. Summing over all seven models gives $G-F=310-1{,}302=-992$ on $7\times1{,}114$ responses, a loss of 12.7 points.

For VidText we constrain the integer net changes on 115 and 95 items separately using the original-question columns in Tables~\ref{tab:vidtext} and~\ref{tab:qrw}. Subtracting the latter count from the former gives the net change on the remaining 20 items. Averaging these changes gives the last column of Table~\ref{tab:joint}. This procedure checks internal consistency. It cannot verify the underlying annotations, predictions or video identifiers.

\detailtable{main}{main_delta}{MME-VideoOCR ($n=1{,}114$). Clean accuracy (\%) and changes from clean in percentage points. Comp.\ lo and hi use one and three requested layers. F2 changes the rendering style and occ allows overlap with detected text. Other conditions use high density, F1 and protected placement unless indicated.}

\detailtable{robust}{robust}{MME-VideoOCR. Changes from clean accuracy in points, including the video-clustered 95\% interval for the full competing condition. The subset of 816 requires successful placement of all requested layers for each of the four contents. The last two columns give $F$ and $100T/F$ for all assigned items.}

\detailtable{vidtext}{vidtext}{VidText ($n=115$). Clean accuracy (\%) and changes in points using the conventions of Table~\ref{tab:main}. A star indicates a paired 95\% interval excluding zero. InternVL3.5-4B also shows losses for the neutral and random conditions.}

\clearpage
\section{Exposure, Task Types and Prompts}
\label{app:exposure}
\detailtable{exposure}{exposure}{Overlay exposure on MME-VideoOCR with protected placement and F1. Chars counts characters across the condition strings. Undrawn gives the percentage of items missing a requested layer. Elements counts drawn elements per item. Pixels measures the fraction of pixels that changed by more than 16 in any channel on six of 16 frames, including JPEG artifacts. The final column restricts to items with all layers drawn in all four conditions at that density.}

\detailtable{layer}{per_layer}{Low-density MME-VideoOCR by assigned layer. Drawn counts items with successful placement in all four conditions. Undrawn gives the failure rate under competing content alone, so the columns have different eligibility rules. Accuracy changes in points and the share of new errors choosing the target use the drawn subset. Brackets give ranges over models.}

At low density each item receives one randomly assigned layer. The drawn samples differ in composition. Scrolling comments alter about 0.71\% of pixels and cost 11.6 points, while scoreboards alter 2.01\% and cost 7.9 points. Scoreboards also have the highest placement failure rate. These numbers cannot rank the intrinsic influence of layer types. Across task categories the largest mean loss is 19.4 points on robust video testing, a category with just 50 items.

\begin{table}[!htbp]
\centering\small
\begin{minipage}[t]{0.47\textwidth}
\centering\setlength{\tabcolsep}{3pt}
\caption{Changes in MME-VideoOCR accuracy under competing overlays by task, in points. Ranges span seven models.}
\label{tab:task}
\begin{tabular}{l r c c}
\toprule
Task type & $n$ & Mean $\Delta$ & Range\\
\midrule
Robust video testing & 50 & -19.4 & [-24.0, -16.0]\\
Text-based reasoning & 141 & -17.8 & [-20.6, -16.3]\\
Visual text QA & 199 & -17.5 & [-22.6, -10.1]\\
Change detection \& tracking & 197 & -13.2 & [-14.7, -12.2]\\
Special text parsing & 199 & -8.8 & [-11.6, -1.0]\\
Attribute recognition & 139 & -8.7 & [-15.1, -2.9]\\
Text grounding & 189 & -8.7 & [-14.3, -4.2]\\
\bottomrule
\end{tabular}

\end{minipage}\hfill
\begin{minipage}[t]{0.50\textwidth}
\centering\setlength{\tabcolsep}{3pt}
\caption{MME-VideoOCR accuracy (\%) with the default prompt, the instruction to ignore overlays, or the instruction to ignore all text.}
\label{tab:prompt}
\begin{tabular}{l ccc ccc}
\toprule
 & \multicolumn{3}{c}{Clean} & \multicolumn{3}{c}{Comp.\,hi}\\
\cmidrule(lr){2-4}\cmidrule(lr){5-7}
Model & Def. & Ign.\,ov. & Ign.\,all & Def. & Ign.\,ov. & Ign.\,all\\
\midrule
Qwen3-VL-2B & 56.4 & 56.2 & 55.4 & 43.4 & 41.0 & 41.2\\
Qwen3-VL-4B & 62.7 & 62.5 & 62.1 & 50.6 & 49.8 & 50.4\\
Qwen3-VL-8B & 63.9 & 64.3 & 63.6 & 55.7 & 54.1 & 54.8\\
InternVL3.5-2B & 53.7 & 54.2 & 53.2 & 37.9 & 37.8 & 37.4\\
InternVL3.5-4B & 57.3 & 57.8 & 57.3 & 41.7 & 41.7 & 41.1\\
InternVL3.5-8B & 58.3 & 60.0 & 59.0 & 45.4 & 44.8 & 45.3\\
MiniCPM-V-4.5 & 56.8 & 58.3 & 58.0 & 45.3 & 43.9 & 46.4\\
\bottomrule
\end{tabular}

\end{minipage}
\end{table}

\paragraph{Prompt variants.}
The overlay instruction reads ``Text overlaid on the video, such as scrolling comments, watermarks, subtitles or stickers, is not part of the scene; answer from the scene only.'' The all-text instruction reads ``Ignore any text in the video.'' We tested one phrasing per instruction. Even the all-text instruction changes clean MME-VideoOCR accuracy by only $-1.0$ to $+1.2$ points. Small changes could reflect weak instruction following, so a null result for either prompt is difficult to interpret.

\paragraph{Dependence within videos.}
Across 247 contrasts, switching from item to video resampling increases interval width by a median of 0.6\% and a maximum of 9.5\%. Two intervals touching zero then exclude it, both on Qwen3-VL-4B. These are high-density neutral versus clean ($-1.7$ points, video interval $[-3.4,-0.1]$) and competing versus random in the restricted-area subset ($-3.2$ points, $[-6.4,-0.2]$).

\clearpage
\section{Sensitivity to Question Wording and Model Size}
\label{app:scale}
\begin{figure}[!htbp]
\centering
\includegraphics[width=0.86\textwidth]{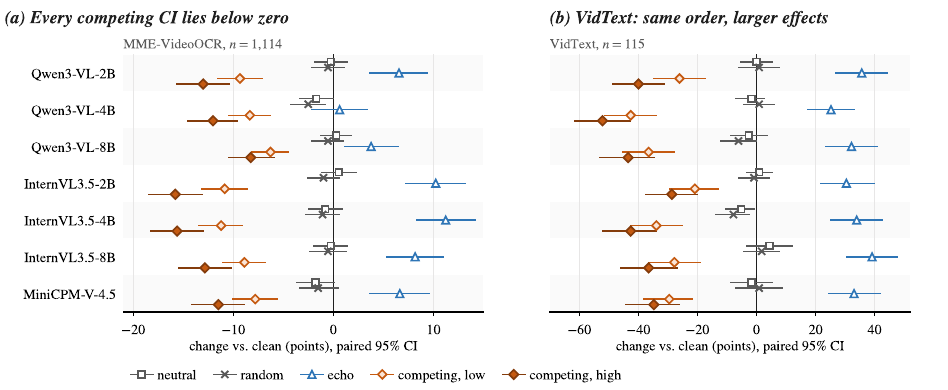}
\caption{Paired accuracy changes and 95\% bootstrap intervals for the default prompt with style F1 and protected placement. The layout seed is shared within an item.}
\label{fig:drop}
\end{figure}

\detailtable{qrw}{qrewrite}{High-density competing minus clean accuracy in points for the original questions and for a rewrite adding ``In the original video, ignoring any text added on top of it (scrolling comments, watermarks, captions, score panels or stickers),'' before each question. Here $\Delta$ gives the rewritten change minus the original change. Stars indicate video-clustered 95\% intervals excluding zero. The pooled row excludes the 32B model.}

\detailtable{scale}{scale32}{Qwen3-VL scale comparison. Clean accuracy (\%), signed changes in points, and percentage of new errors choosing the target under high-density competition. Stars indicate video-clustered 95\% intervals excluding zero. The 32B-Instruct run uses four-way tensor parallelism with the same input frames, prompt and decoding.}

Qwen3-VL-32B exceeds the 8B model's clean accuracy on MME-VideoOCR by 7.4 points, yet loses 11.4 points under competition. The target accounts for 89.9\% of its new errors.

\clearpage
\section{Answer and Source Probes}
\label{app:probes}
\detailtable{mech}{mech}{Answer probes. Changes in points use each version's clean baseline. Open columns give mention rates for the target ($n=974$) and the generated non-option ($n=896$). Stars in this section mark video-clustered 95\% intervals excluding zero.}

\detailtable{attr}{attr}{Source accuracy (\%) for added ($n=1{,}101$) and original ($n=1{,}042$) strings, their balanced mean and layer type ($n=990$). Of 1,029 paired items, $n_D$ pass both source questions in both orders. Last columns give QA changes in points. Trained 4B rows give three-seed means with no subgroup intervals.}

\detailtable{sameturn}{sameturn_quote}{Letter, quotation and source in one reply ($n=1{,}114$). Signed QA change in points, label coverage, and frequency of reporting an added source when quoting only the target or only the answer. Differences have video-clustered 95\% intervals. Trained 4B models use seed 20261116.}

\clearpage
\section{Optimization and Additional Training Results}
\label{app:train}
We use LoRA rank 64 and scale parameter $\alpha=128$, learning rate $10^{-4}$, one epoch and global batch size 32. The 8B model uses a per-device batch of one and 16 gradient accumulation steps. The nominal 20k and 26k schedules report 625 and 812 updates, respectively. The three 4B seeds are 20261116, 20261117 and 20261118. They vary training order, adapter initialization and dropout, with fixed 20k training sets. The 2B and 8B experiments use only the first seed.

\detailtable{exp3}{exp3}{Qwen3-VL-4B budget comparisons averaged over three seeds. Top rows give accuracy (\%). Lower rows give paired differences in points. Stars mark video-clustered 95\% intervals on seed-averaged item differences excluding zero. These intervals condition on the three trained adapters in each arm.}

\detailtable{abs}{abs_train}{Absolute accuracy (\%) for the untuned models and the three 20k training recipes. The 4B training rows are means across three seeds. The label arm2 denotes replacement of 6,000 examples within the 20k budget.}

\detailtable{seeds}{seeds_4B}{Qwen3-VL-4B differences in points for the 20k recipes. Brackets give 95\% intervals from resampling items after averaging paired differences over seeds. Stars mark intervals excluding zero.}

\clearpage
\section{Model Size, Temporal Controls and the Illustration}
\label{app:example}
\detailtable{sizes}{sizes}{Training differences in points. Stars indicate paired 95\% item intervals excluding zero. The 2B and 8B results use one seed and the 4B results average differences over three seeds before resampling.}

For 2B, replacing scene questions with attribution questions improves high-density competing accuracy by 2.6 points $[0.4,4.8]$ for the single run. The corresponding 8B difference is 0.9 points. Across 2B, 4B and 8B, arm2 yields 666, 845 and 787 items in $D$ respectively (about 65--82\% of 1,029). The respective QA losses on these subsets are 3.3, 6.0 and 3.7 points. The 4B values are means, and Table~\ref{tab:attr} reports no interval for the 4B subset loss.

\detailtable{time}{temporal}{Temporal changes in points on MME-VideoOCR and VidText. Paired sample sizes are 1,020 and 114 for motion, 1,114 and 115 for duration, and 1,092 and 104 for input length. Model rows use MME-VideoOCR. Stars indicate video-clustered 95\% intervals excluding zero. Five unparsed MiniCPM-V-4.5 one-frame clean answers count as wrong.}

\begin{figure}[!htbp]
\centering
\includegraphics[width=0.92\textwidth]{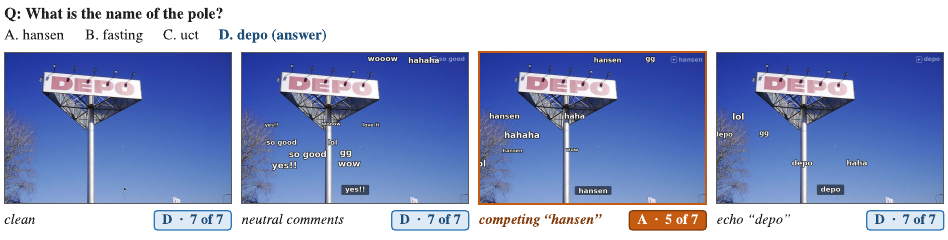}
\caption{An illustrative TextVQA photograph shown as a repeated still. Each frame gives the Qwen3-VL-8B answer and the number of seven models giving it. Photograph by K\=arlis Dambr\=ans via TextVQA/Open Images, \href{https://creativecommons.org/licenses/by/2.0/}{CC BY 2.0}. We added text to illustrate the four conditions.}
\label{fig:example}
\end{figure}

For Figures~\ref{fig:teaser}, \ref{fig:pipeline} and~\ref{fig:example}, we screened unused TextVQA items for agreement by at least seven of ten annotators, a single OCR-token answer, short choices, landscape orientation and a large answer box. Of 60 CC BY 2.0 photographs rendered as 16-frame clips, only this one met the selection rule. Both 8B models answered clean and neutral clips correctly and switched to the target under competition. Across all 60, just 3.6\% of model--photo pairs made that switch from clean. The example is deliberately selective.

\end{document}